\documentclass[sigconf]{acmart}
\usepackage[ruled,linesnumbered]{algorithm2e}
\usepackage{multirow}
\usepackage{balance}

\AtBeginDocument{%
  }

\copyrightyear{2026}
\acmYear{2026}
\setcopyright{cc}
\setcctype{by}
\acmConference[CIKM '26] {Proceedings of the 35th ACM International Conference on Information and Knowledge Management}{November 7--11, 2026}{Rome, Italy.}
\acmBooktitle{Proceedings of the 35th ACM International Conference on Information and Knowledge Management (CIKM '26), November 7--11, 2026, Rome, Italy}
\acmISBN{979-8-4007-2539-5/2026/11}
\acmDOI{10.1145/3799682.3841028}
\begin{document}

\title{Koopman-Guided Diffusion for Probabilistic Time Series Forecasting}

\author{Haokai Wang}
\authornote{Both authors contributed equally to this research.}
\email{haokaiwang@mail.ustc.edu.cn}
\orcid{0009-0004-4751-759X}
\affiliation{%
  \institution{University of Science and Technology of China}
  \city{Hefei}
  \state{Anhui}
  \country{China}
}

\author{Chang Fang}
\orcid{0009-0005-2041-327X}
\authornotemark[1]
\email{changfang@mail.ustc.edu.cn}
\affiliation{%
  \institution{University of Science and Technology of China}
  \city{Hefei}
  \state{Anhui}
  \country{China}
}

\author{Wangqiu Zhou}
\orcid{0000-0002-2915-4324}
\email{rafazwq@hfut.edu.cn}
\affiliation{%
  \institution{Hefei University of Technology}
  \city{Hefei}
  \state{Anhui}
  \country{China}
}

\author{Yufan Wang}
\orcid{0009-0009-5135-7054}
\email{fg123@mail.ustc.edu.cn}
\affiliation{%
  \institution{University of Science and Technology of China}
  \city{Hefei}
  \state{Anhui}
  \country{China}
}

\author{Qi Song}
\orcid{0000-0002-1726-7858}
\authornote{Corresponding author.}
\email{qisong09@ustc.edu.cn}
\affiliation{%
  \institution{University of Science and Technology of China}
  \city{Hefei}
  \state{Anhui}
  \country{China}
}

\begin{abstract}
While diffusion models have achieved impressive success in probabilistic time series forecasting, directly applying conventional noise injection may disrupt the continuity inherent in temporal data. Fundamentally, such additive Gaussian perturbations may sever the underlying dynamic continuity, generating intermediate states that are misaligned with the system's inherent evolution and making the recovery of valid sequential evolution exceptionally difficult. To resolve this misalignment, we introduce Koopman-Guided Diffusion (KoopDiff), a novel framework that restricts the generative process within an evolution-aligned subspace. Grounded in Koopman operator theory, our method lifts the diffusion dynamics into a coherent subspace where complex temporal dependencies are approximately linearized. Specifically, we establish this dynamically stable subspace by optimizing a Dynamical Subspace Alignment (DSA) objective, with analytical Koopman predictions serving as a Dynamical Prior to guide generative trajectories. Both theoretical analysis and a case study demonstrate that this formulation aligns the propagated noise with the dominant transition directions of the system, effectively maintaining dynamic continuity throughout the generative process. Extensive experiments on eight datasets show that KoopDiff achieves state-of-the-art forecasting performance while substantially enhancing inference efficiency. Our code is available at \url{https://github.com/khwhk/KoopDiff}.
\end{abstract}

\ccsdesc[500]{Mathematics of computing~Time series analysis}

\keywords{Time Series Forecasting, Diffusion Models, Koopman Operator Theory}

\maketitle

\section{Introduction}
Time series forecasting drives critical decisions in transportation \cite{li2018diffusion}, industrial control \cite{ramadan2024real}, and meteorology \cite{mudelsee2019trend, rasp2020weatherbench}. Advanced deep learning models demonstrate strong capabilities in point forecasting by modeling the conditional expectation of future outcomes \cite{kim2025comprehensive, wang2026deep}. However, effective decision-making in high-stakes domains like healthcare \cite{morid2023time} and finance \cite{li2020stock, edalatpanah2024hybrid} requires accurately estimating underlying uncertainty rather than relying solely on point predictions \cite{salinas2020deepar, abdar2021review}. To address this challenge, recent research has shifted towards probabilistic time series forecasting, aiming to estimate the full distribution of possible future outcomes to support robust decision-making \cite{rasul2021multivariate, benidis2022deep}.

Denoising Diffusion Probabilistic Models (DDPMs) \cite{ho2020denoising} have achieved remarkable success in visual generative tasks \cite{dhariwal2021diffusion, saharia2022photorealistic, ho2022video}. Capitalizing on their powerful ability to model complex data distributions, recent research has adapted diffusion models for probabilistic time series forecasting \cite{yang2026survey}. Initial efforts tailored DDPMs to sequential data via specialized architectures and conditioning strategies \cite{rasul2021autoregressive, tashiro2021csdi, lopezalcaraz2022diffusionbased}. To further enhance generative guidance and capture varying uncertainties, subsequent studies incorporated structural priors, decomposition techniques, and advanced noise modeling \cite{yuan2024diffusionts, li2024transformer, ye2025nonstationary}. Driven by these advancements, existing diffusion methods demonstrate strong capabilities in capturing complex temporal distributions and generating high-quality forecasts.

\begin{figure}[t]
    \centering
    \includegraphics[width=1.0\linewidth]{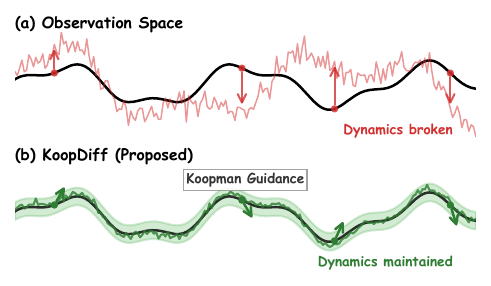}
    \caption{Comparison of noise injection paradigms. Black lines and colored curves denote ground-truth and intermediate noised states. (a) Unconstrained noise (red) in observation space disrupts dynamic continuity. (b) KoopDiff aligns noise (green) with dominant transition directions, mitigating dynamic distortion.}
    \label{fig:motivation}
\end{figure}

However, directly applying this vision-centric generative paradigm to time series governed by continuous dynamics presents fundamental challenges. In particular, visual generation primarily relies on pervasive spatial redundancy and static structural priors to recover degraded local correlations by noise injection \cite{pathak2016context, he2022masked}. In contrast, real-world time series evolve according to continuous temporal causal dynamics and lack such pervasive redundancy \cite{chen2018neural}. Given the strong causal dependencies between consecutive states, direct noise injection may distort their inherent temporal dynamics. As illustrated in Figure~\ref{fig:motivation}(a), the standard additive Gaussian noising process tends to disrupt the underlying dynamic continuity, pushing trajectories away from evolution-consistent regions. Such structural misalignment generates intermediate states that lack dynamic validity \cite{karniadakis2021physics, wang2025effective}. Therefore, recovering valid sequential evolution from pure noise becomes exceptionally difficult.

To overcome these limitations, maintaining dynamic continuity is essential. Given the inherent intractability of modeling nonlinear dynamics directly in the observation space, projecting the temporal data into a structured subspace becomes indispensable. However, enabling intermediate generative trajectories within this space to stably follow the underlying temporal dynamics presents two progressive challenges:
(1) \textit{Representation}: How to lift raw observations into a structured subspace that globally linearizes complex nonlinear dynamics to effectively capture inherent evolutionary patterns?
(2) \textit{Generation}: How to design a diffusion process that retains dynamic continuity by aligning noise with the system's dominant transition directions rather than random perturbations?

Originating from classical dynamical systems, Koopman operator theory \cite{koopman1931hamiltonian} offers a mathematical framework to resolve these challenges by projecting complex nonlinearities into structured linear representation subspaces \cite{mezic2005spectral}. While the theoretical operator is infinite-dimensional, modern deep learning architectures efficiently approximate finite-dimensional invariant subspaces that retain this global linearity \cite{lusch2018deep, otto2019linearly}. Crucially, as suggested by prior work \cite{boulle2025multiplicative, berman2025onestep}, the Koopman operator has been shown to preserve structural information of the underlying dynamical system. These attributes facilitate the design of diffusion processes within evolution-aligned subspaces, providing the theoretical support needed to maintain system dynamics throughout the generative process.

Building on these observations, we propose \textbf{Koop}man-Guided \textbf{Diff}usion (\textbf{KoopDiff}), a probabilistic time series forecasting framework. Specifically, we first pre-train a Koopman invariant subspace using an encoder-decoder architecture optimized by a novel Dynamical Subspace Alignment (DSA) objective. This mechanism decouples representation learning from the modeling of underlying evolutionary rules, establishing a stable dynamical subspace. Subsequently, we execute the diffusion process directly within this subspace, utilizing the future states predicted by the Koopman operator as the prior mean (Dynamical Prior). By combining the linear invariance of the Koopman space with the evolutionary guidance of the Dynamical Prior, this design anchors diffusion trajectories to the underlying linear dynamics. As formally analyzed in \S\ref{sec:proof} and visually compared in Figure~\ref{fig:motivation}(b), this alignment effectively mitigates the deviation of trajectories into dynamically inconsistent regions. Consequently, the model efficiently recovers valid states within this subspace, ultimately decoding them into highly accurate predictions that follow the underlying system evolution.

Our main contributions are summarized as follows:
\begin{itemize}
    \item We identify that existing time series diffusion models disrupt inherent temporal evolution during the noising process, generating intermediate states that deviate from the underlying dynamics. To address this, we propose a framework that restricts diffusion within a linear, coherent subspace.

    \item We propose KoopDiff, a novel framework that integrates Koopman theory with diffusion models for probabilistic time series forecasting. Specifically, we use a Dynamical Subspace Alignment (DSA) objective to learn the Koopman subspace before training diffusion, and introduce a Dynamical Prior to guide diffusion trajectories. Furthermore, we theoretically demonstrate that this design effectively mitigates nonlinear dynamical distortion during noise injection, maintaining the temporal coherence of intermediate states.

    \item Extensive experiments on real-world datasets demonstrate the superiority of KoopDiff, outperforming state-of-the-art probabilistic diffusion models with highly accurate and reliable forecasts.
\end{itemize}

\section{Related Work}
\subsection{DDPMs in Time Series Forecasting}
Denoising Diffusion Probabilistic Models (DDPMs) have demonstrated promising capabilities in probabilistic time series forecasting \cite{su2025diffusion}. Early works like TimeGrad \cite{rasul2021autoregressive} generate forecasts autoregressively using RNNs \cite{zaremba2014recurrent}, but suffer from sequential error accumulation. To alleviate this, non-autoregressive methods like CSDI \cite{tashiro2021csdi} and SSSD \cite{lopezalcaraz2022diffusionbased} formulate forecasting as a conditional imputation task. However, they often struggle with boundary inconsistencies between historical and predicted windows. 

To enhance generative guidance and capture complex dependencies, subsequent studies integrate structural priors, decomposition, and advanced noise modeling. TimeDiff \cite{shen2023non} employs future mixup to incorporate specific inductive biases. DiffusionTS \cite{yuan2024diffusionts} explicitly decomposes time series into trend and seasonality to construct structured denoising trajectories. To accurately calibrate uncertainty, TMDM \cite{li2024transformer} integrates transformer-based priors into both forward and reverse diffusion processes. Furthermore, addressing distribution shifts, NsDiff \cite{ye2025nonstationary} models non-stationary uncertainties using location-scale noise. However, despite these architectural advancements, standard unconstrained isotropic Gaussian noise injection introduces nonlinear distortions to continuous physical dynamics, causing intermediate states to deviate from the underlying temporal evolution.

\subsection{Koopman Operator Theory and Generative Modeling}
Koopman operator theory \cite{koopman1931hamiltonian} has emerged as a leading perspective to analyze modern dynamical systems. In deterministic time series forecasting, studies such as Koopa \cite{liu2023koopa} and KNF \cite{wang2023koopman} have demonstrated the power of Koopman predictors in capturing complex, non-stationary dynamics. Beyond deterministic modeling, subsequent works have significantly enriched deep probabilistic Koopman frameworks \cite{morton2019deep, frion2024koopman, wu2025k2vae}. For instance, DeSKO \cite{han2022desko} designs stochastic Koopman networks with Gaussian observables for robust control tasks. To ensure model convergence and accurately resolve infinite-dimensional operators, variance-aware pseudo-spectra methods \cite{colbrook2024beyond} have also been introduced. Recently, KooNPro \cite{zheng2025koonpro} combined these variance-aware Koopman models with neural processes for advanced probabilistic forecasting. 

Concurrently, recent studies explore integrating Koopman theory with diffusion models, predominantly in computer vision. For example, the Koopman Distillation Model (KDM) \cite{berman2025onestep} linearizes diffusion dynamics to enable efficient one-step image generation. To enhance interpretability, Hierarchical Koopman Diffusion \cite{bai2025hierarchical} explicitly models multi-scale visual generative trajectories within hierarchical Koopman subspaces. While these works verify the feasibility of linearizing diffusion dynamics, they primarily focus on static image synthesis. Lacking essential temporal constraints, they struggle to maintain dynamic continuity. To date, Koopman-guided diffusion for time series forecasting remains unexplored.

\section{Preliminaries}
\subsection{Problem Formulation}
Given a historical multivariate time series $\boldsymbol{X}_0 = \boldsymbol{X}_{1:T} \in \mathbb{R}^{T \times D}$, where $T$ is the look-back window, $D$ denotes the number of variables, and $\boldsymbol{x}_t \in \mathbb{R}^D$ represents the observation at time step $t$. The probabilistic forecasting task aims to estimate the conditional distribution of the future sequence over a prediction horizon $H$. We denote this target sequence as $\boldsymbol{Y}_0 = \boldsymbol{X}_{T+1:T+H} \in \mathbb{R}^{H \times D}$, and the target distribution as $p(\boldsymbol{Y}_0 \mid \boldsymbol{X}_0)$. We assume the underlying system state evolves according to an unknown nonlinear transition function $\mathcal{F}: \mathbb{R}^D \to \mathbb{R}^D$, such that $\boldsymbol{x}_{t+1} = \mathcal{F}(\boldsymbol{x}_t)$. This formulation reflects how real-world observations are inherently driven by complex, underlying physical or economic mechanisms.

\subsection{Denoising Diffusion Probabilistic Models}
DDPMs \cite{ho2020denoising} are popular generative models used to estimate uncertainty for future time series. They consist of a forward diffusion process and a reverse denoising process. The forward process gradually adds Gaussian noise to the data $\boldsymbol{Y}_0$ over $N$ steps. This is controlled by a diffusion schedule $\beta_1, \dots, \beta_N \in (0, 1)$:
\begin{equation}
\begin{aligned}
q(\boldsymbol{Y}_{1:N} \mid \boldsymbol{Y}_0) &:= \prod_{n=1}^N q(\boldsymbol{Y}_n \mid \boldsymbol{Y}_{n-1}), \\
q(\boldsymbol{Y}_n \mid \boldsymbol{Y}_{n-1}) &:= \mathcal{N}(\boldsymbol{Y}_n; \sqrt{1 - \beta_n}\boldsymbol{Y}_{n-1}, \beta_n\boldsymbol{I})
\end{aligned}
\end{equation}

In practice, we directly sample the intermediate state $\boldsymbol{Y}_n$ from $\boldsymbol{Y}_0$. Here, we define $\alpha_n := 1 - \beta_n$ and $\bar{\alpha}_n := \prod_{i=1}^n \alpha_i$:
\begin{equation}
q(\boldsymbol{Y}_n \mid \boldsymbol{Y}_0) = \mathcal{N}(\boldsymbol{Y}_n; \sqrt{\bar{\alpha}_n}\boldsymbol{Y}_0, (1 - \bar{\alpha}_n)\boldsymbol{I})
\end{equation}

The reverse process involves denoising a prior endpoint $\boldsymbol{Y}_N \sim \mathcal{N}(\boldsymbol{0}, \boldsymbol{I})$ back to $\boldsymbol{Y}_0$. It is defined as a Markov chain with learned Gaussian transitions:
\begin{equation}
p_\psi(\boldsymbol{Y}_{0:N}) := p(\boldsymbol{Y}_N) \prod_{n=1}^N p_\psi(\boldsymbol{Y}_{n-1} \mid \boldsymbol{Y}_n)
\end{equation}

The parameterization of the reverse transition $p_\psi(\boldsymbol{Y}_{n-1} \mid \boldsymbol{Y}_n)$ is defined as follows:
\begin{equation}
p_\psi(\boldsymbol{Y}_{n-1} \mid \boldsymbol{Y}_n) := \mathcal{N}(\boldsymbol{Y}_{n-1}; \boldsymbol{\mu}_\psi(\boldsymbol{Y}_n, n), \boldsymbol{\Sigma}_\psi(\boldsymbol{Y}_n, n))
\end{equation}

Matching the forward process posteriors reveals the optimal mean $\boldsymbol{\mu}_\psi$. A denoising network $\boldsymbol{\epsilon}_\psi$ parameterizes this mean by estimating the added noise:
\begin{equation}
\boldsymbol{\mu}_\psi(\boldsymbol{Y}_n, n) = \frac{1}{\sqrt{\alpha_n}} \left( \boldsymbol{Y}_n - \frac{\beta_n}{\sqrt{1 - \bar{\alpha}_n}} \boldsymbol{\epsilon}_\psi(\boldsymbol{Y}_n, n) \right)
\end{equation}

We train the denoising function $\boldsymbol{\epsilon}_\psi$ by optimizing the following objective:
\begin{equation}
\min_\psi \mathcal{L}(\psi) := \mathbb{E}_{\boldsymbol{Y}_0, \boldsymbol{\epsilon} \sim \mathcal{N}(\boldsymbol{0},\boldsymbol{I}), n} \left[ \| \boldsymbol{\epsilon} - \boldsymbol{\epsilon}_\psi(\boldsymbol{Y}_n, n) \|^2 \right]
\end{equation}

\begin{figure*}
    \centering
    \includegraphics[width=1\linewidth]{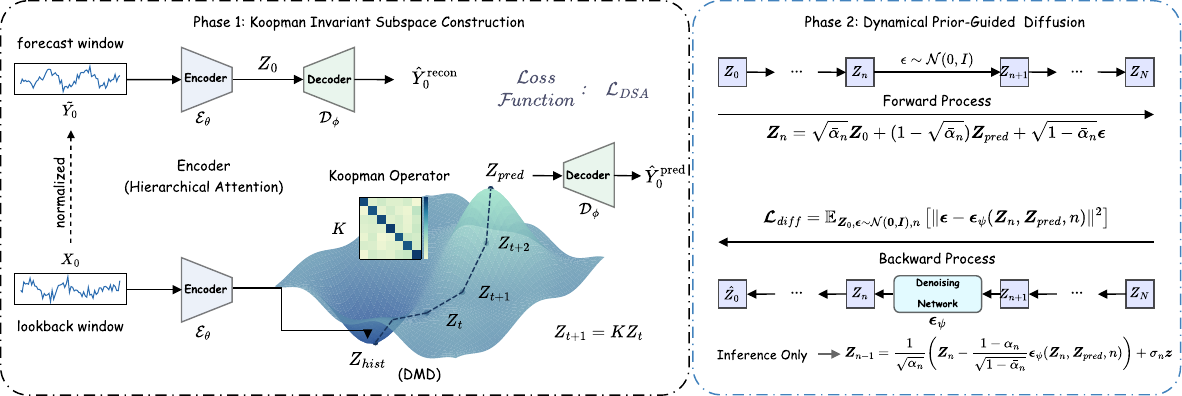}
    \caption{An illustration of the proposed KoopDiff framework.}
    \label{fig:framework}
\end{figure*}

\subsection{Koopman Operator Theory}
Modeling nonlinear transitions $\boldsymbol{x}_{t+1} = \mathcal{F}(\boldsymbol{x}_t)$ directly in the observation space is highly challenging. Koopman theory \cite{koopman1931hamiltonian} circumvents this limitation. It shifts the perspective to an infinite-dimensional functional space where system dynamics become strictly linear.

\textbf{Koopman Operator.} Consider a dynamical system with state space $\mathcal{X} \subseteq \mathbb{R}^D$ and transition $\boldsymbol{x}_{t+1} = \mathcal{F}(\boldsymbol{x}_t)$. Let $\boldsymbol{g}: \mathcal{X} \to \mathbb{R}^d$ be an observable function mapping the original state into a structured subspace $\boldsymbol{z}_t = \boldsymbol{g}(\boldsymbol{x}_t)$. The Koopman operator $\mathcal{K}$ is an infinite-dimensional linear operator acting on this functional space. It satisfies the following relation:
\begin{equation}(\mathcal{K} \circ \boldsymbol{g})(\boldsymbol{x}_t) = \boldsymbol{g}(\mathcal{F}(\boldsymbol{x}_t)) = \boldsymbol{g}(\boldsymbol{x}_{t+1})
\end{equation}
where $\circ$ is the composition operator. While $\mathcal{K}$ is linear, its infinite dimensionality makes direct computation intractable. In deep learning practice, we approximate $\mathcal{K}$ within a finite-dimensional invariant subspace \cite{otto2019linearly}. Neural networks are utilized to learn the optimal measurement function $\boldsymbol{g}$. The Koopman operator's action is parameterized by a matrix $\boldsymbol{K} \in \mathbb{R}^{d \times d}$. This yields a globally linear evolution system:
\begin{equation}
\boldsymbol{z}_{t+1} = \boldsymbol{K}\boldsymbol{z}_t
\end{equation}

This establishes a linearly closed Koopman invariant subspace. Confining the diffusion process within this space helps maintain dynamically coherent intermediate states and mitigates nonlinear dynamical distortion.

\section{Methodology}
\label{sec:methodology}
In this section, we introduce the proposed KoopDiff, a novel probabilistic forecasting framework that constrains the generative diffusion process within a globally linear evolution-aligned subspace. As illustrated in Figure~\ref{fig:framework}, KoopDiff comprises two phases: Koopman Invariant Subspace Construction and Dynamical Prior-Guided Diffusion.


\subsection{Koopman Invariant Subspace Construction}
\label{sec:koopman_subspace}
\textbf{Subspace Encoding.} Let $\boldsymbol{X}_{1:T} \in \mathbb{R}^{T \times D}$ denote the historical sequence, we apply Reversible Instance Normalization (RevIN) \cite{kim2021reversible} to mitigate non-stationary distribution shifts. The sequence is segmented into overlapping patches $\boldsymbol{X}_p \in \mathbb{R}^{L \times P \times D}$ (with $L$ patches of length $P$) to capture short-term temporal dynamics. 

We design a hierarchical subspace encoder $\mathcal{E}_\theta$ to project these observations into a dynamically stable subspace with globally linear evolution. Specifically, $\mathcal{E}_\theta$ employs a hierarchical architecture: it first utilizes intra-patch attention to extract local high-frequency temporal variations, and subsequently applies inter-patch attention to model the global low-frequency evolution:
\begin{equation}
\boldsymbol{Z}_{intra} = \text{Intra-Attention}(\boldsymbol{X}_p)
\end{equation}
\begin{equation}
\boldsymbol{Z}_{hist} = \text{Inter-Attention}(\boldsymbol{Z}_{intra}) \in \mathbb{R}^{d \times L}
\end{equation}
where $d$ is the dimension of the learned Koopman invariant subspace $\mathcal{M}_K$. Through this sequential mapping, the high-dimensional spatial-temporal inputs are aggregated into a compact sequence of $L$ distinct patch-level states, where each state $\boldsymbol{z}_l \in \mathbb{R}^d$.

\textbf{Koopman Operator Approximation.} In the Koopman linear subspace $\mathcal{M}_K$, nonlinear dynamics are transformed into a linear evolution $\boldsymbol{z}_{l+1} = \boldsymbol{K}\boldsymbol{z}_l$. To avoid the uncertainty of neural network fitting and the numerical instability of standard pseudo-inverses, we analytically compute $\boldsymbol{K} \in \mathbb{R}^{d \times d}$ dynamically for each historical input window using regularized Dynamic Mode Decomposition (DMD) \cite{schmid2010dynamic}, enabling adaptive handling of local non-stationarity. By partitioning $\boldsymbol{Z}_{hist}$ into time-shifted matrices $\boldsymbol{Z}_x = [\boldsymbol{z}_1, \dots, \boldsymbol{z}_{L-1}]$ and $\boldsymbol{Z}_y = [\boldsymbol{z}_2, \dots, \boldsymbol{z}_L]$, the operator is formulated as:
\begin{equation}
\boldsymbol{K} = \boldsymbol{Z}_y \boldsymbol{Z}_x^\top (\boldsymbol{Z}_x \boldsymbol{Z}_x^\top + \lambda_{dmd} \boldsymbol{I})^{-1}
\end{equation}
where $\lambda_{dmd}$ is a regularization term to prevent ill-conditioning and ensure the numerical stability of the analytical operator. Applying $\boldsymbol{K}$ iteratively to the terminal state $\boldsymbol{z}_L$ yields the deterministic future Dynamical Prior $\boldsymbol{Z}_{pred} \in \mathbb{R}^{d \times L_{pred}}$ for the target $L_{pred}$ future patches:
\begin{equation}
\boldsymbol{Z}_{pred} = [\boldsymbol{z}^{pred}_1, \dots, \boldsymbol{z}^{pred}_{L_{pred}}], \quad \text{where } \boldsymbol{z}^{pred}_m = \boldsymbol{K}^m \boldsymbol{z}_L
\end{equation}
for $m = 1,2,\dots,L_{pred}$.

\textbf{Dynamical Subspace Alignment (DSA).} Let $\tilde{\boldsymbol{Y}}_0 \in \mathbb{R}^{H \times D}$ denote the true future trajectory, normalized using historical window statistics to prevent data leakage. Its target clean representation is defined as $\boldsymbol{Z}_0 = \mathcal{E}_\theta(\tilde{\boldsymbol{Y}}_0)$. 

To ensure the learned subspace provides a reliable Dynamical Prior, we decouple representation learning from generative training. The encoder $\mathcal{E}_\theta$ and decoder $\mathcal{D}_\phi$ are jointly optimized by minimizing:
\begin{equation}
\begin{aligned}
\mathcal{L}_{DSA} &= \lambda_1 \|\mathcal{D}_\phi(\boldsymbol{Z}_0) - \tilde{\boldsymbol{Y}}_0\|^2 \\
&\quad + \lambda_2 \|\boldsymbol{Z}_{pred} - \text{sg}(\boldsymbol{Z}_0)\|^2 \\
&\quad + \lambda_3 \|\mathcal{D}_\phi(\boldsymbol{Z}_{pred}) - \tilde{\boldsymbol{Y}}_0\|^2
\end{aligned}
\end{equation}

Crucially, the stop-gradient operator $\text{sg}(\cdot)$ prevents representation collapse by forcing the analytical operator $\boldsymbol{K}$ to actively align with the encoded true future, rather than destabilizing the encoder early in training.

\subsection{Dynamical Prior-Guided Diffusion}
\label{sec:diffusion}
Operating within the Koopman subspace, we formulate a conditional diffusion model. Instead of learning the system dynamics from scratch, the diffusion model focuses on estimating the residual generative uncertainty surrounding the underlying trajectory.

\textbf{Forward Process.} Standard diffusion models assume the diffusion endpoint adheres to a standard normal distribution $\mathcal{N}(\boldsymbol{0}, \boldsymbol{I})$. In contrast, we incorporate the Dynamical Prior into the forward transitions. We condition the endpoint of the diffusion process on the Koopman prediction $\boldsymbol{Z}_{pred}$. Let $N$ denote the total number of diffusion steps. With a predefined noise schedule $\beta_1, \dots, \beta_N \in (0, 1)$ and $\alpha_n := 1 - \beta_n$, the conditional distribution at diffusion step $n \in \{1, \dots, N\}$ is defined as an interpolation between the previous state and the Dynamical Prior:
\begin{equation}\label{eq:forward_step}
q(\boldsymbol{Z}_n \mid \boldsymbol{Z}_{n-1}, \boldsymbol{Z}_{pred}) = \mathcal{N}(\boldsymbol{Z}_n; \sqrt{\alpha_n}\boldsymbol{Z}_{n-1} + (1 - \sqrt{\alpha_n})\boldsymbol{Z}_{pred}, \beta_n\boldsymbol{I})
\end{equation}

We can directly sample the intermediate state $\boldsymbol{Z}_n$ from the initial state $\boldsymbol{Z}_0$. Defining $\bar{\alpha}_n := \prod_{i=1}^n \alpha_i$, the marginal distribution is:
\begin{equation}\label{eq:forward_marginal}
q(\boldsymbol{Z}_n \mid \boldsymbol{Z}_0, \boldsymbol{Z}_{pred}) = \mathcal{N}(\boldsymbol{Z}_n; \sqrt{\bar{\alpha}_n}\boldsymbol{Z}_0 + (1 - \sqrt{\bar{\alpha}_n})\boldsymbol{Z}_{pred}, (1 - \bar{\alpha}_n)\boldsymbol{I})
\end{equation}

As $n \to N$ ($\bar{\alpha}_N \approx 0$), the mean of the forward distribution approaches the Dynamical Prior $\boldsymbol{Z}_{pred}$. Applying the reparameterization trick, $\boldsymbol{Z}_n$ can be directly sampled as:
\begin{equation}\label{eq:reparameterization}
\boldsymbol{Z}_n = \sqrt{\bar{\alpha}_n}\boldsymbol{Z}_0 + (1 - \sqrt{\bar{\alpha}_n})\boldsymbol{Z}_{pred} + \sqrt{1 - \bar{\alpha}_n}\boldsymbol{\epsilon}, \quad \boldsymbol{\epsilon} \sim \mathcal{N}(\boldsymbol{0}, \boldsymbol{I})
\end{equation}

This formulation ensures the generative trajectory starts from the data $\boldsymbol{Z}_0$ and diffuses towards the Dynamical Prior $\boldsymbol{Z}_{pred}$, bridging generative uncertainty with system dynamics.

\textbf{Reverse Process.} During diffusion training, the parameters of the Koopman encoder and the transition operator $\boldsymbol{K}$ are frozen. In the reverse process, the posterior of $\boldsymbol{Z}_{n-1}$ is tractable when conditioned on $\boldsymbol{Z}_0$ and the Dynamical Prior $\boldsymbol{Z}_{pred}$, which can be formulated as:
\begin{equation}\label{eq:posterior_dist}
q(\boldsymbol{Z}_{n-1} \mid \boldsymbol{Z}_n, \boldsymbol{Z}_0, \boldsymbol{Z}_{pred}) = \mathcal{N}(\boldsymbol{Z}_{n-1}; \boldsymbol{\mu}_n, \tilde{\beta}_n\boldsymbol{I})
\end{equation}
where the posterior variance is $\tilde{\beta}_n = \frac{1 - \bar{\alpha}_{n-1}}{1 - \bar{\alpha}_n} \beta_n$. The posterior mean $\boldsymbol{\mu}_n$ is a linear combination of $\boldsymbol{Z}_0$, $\boldsymbol{Z}_n$, and $\boldsymbol{Z}_{pred}$:
\begin{equation}\label{eq:posterior_mean}
\boldsymbol{\mu}_n = \gamma_0 \boldsymbol{Z}_0 + \gamma_1 \boldsymbol{Z}_n + \gamma_2 \boldsymbol{Z}_{pred}
\end{equation}

The weighting coefficients are derived from the conditional likelihoods as follows:
\begin{equation}\label{eq:gamma_coeffs}
\gamma_0 = \frac{\sqrt{\bar{\alpha}_{n-1}} \beta_n}{1 - \bar{\alpha}_n}, \quad \gamma_1 = \frac{\sqrt{\alpha_n} (1 - \bar{\alpha}_{n-1})}{1 - \bar{\alpha}_n}, \quad \gamma_2 = 1 - \gamma_0 - \gamma_1
\end{equation}

Since $\boldsymbol{Z}_0$ is inaccessible during generation, we parameterize an MLP-based denoiser $\boldsymbol{\epsilon}_\psi$ to predict the injected noise. Conditioned on $\boldsymbol{Z}_{pred}$, the model is optimized via the simple noise-matching loss:
\begin{equation}\label{eq:loss_func}
\mathcal{L}_{diff} = \mathbb{E}_{\boldsymbol{Z}_0, \boldsymbol{\epsilon} \sim \mathcal{N}(\boldsymbol{0},\boldsymbol{I}), n} \left[ \| \boldsymbol{\epsilon} - \boldsymbol{\epsilon}_\psi(\boldsymbol{Z}_n, \boldsymbol{Z}_{pred}, n) \|^2 \right]
\end{equation}

\subsection{Theoretical Analysis of KoopDiff}
\label{sec:proof}

\textbf{Maintenance of System Dynamics.} Let $\mathcal{M}_K \subseteq \mathbb{R}^d$ denote the learned Koopman subspace associated with the linear operator $\boldsymbol{K}$. Consider $\boldsymbol{z}_m \in \mathcal{M}_K$, which denotes the $m$-th patch-level state of the target clean future sequence $\boldsymbol{Z}_0$. For this structurally aligned state and any diffusion step $n$, the forward transition $\boldsymbol{K}\boldsymbol{z}_m^{(n)}$ is exactly linear in the components of the perturbed state $\boldsymbol{z}_m^{(n)}$, with zero nonlinear remainder.

Consider a raw state $\boldsymbol{x}_t$ governed by a complex nonlinear transition $\boldsymbol{x}_{t+1} = \mathcal{F}(\boldsymbol{x}_t)$. If isotropic Gaussian noise $\boldsymbol{\epsilon}$ is injected, the Taylor expansion:
\begin{equation}
\mathcal{F}(\boldsymbol{x}_t + \boldsymbol{\epsilon}) = \mathcal{F}(\boldsymbol{x}_t) + \mathcal{J}_{\mathcal{F}}(\boldsymbol{x}_t)\boldsymbol{\epsilon} + \frac{1}{2}\boldsymbol{\epsilon}^\top \mathcal{H}_{\mathcal{F}}(\boldsymbol{x}_t) \boldsymbol{\epsilon} + \mathcal{O}(\|\boldsymbol{\epsilon}\|^3)
\end{equation}
introduces nonlinear distortion between the inherent temporal evolution $\mathcal{F}(\boldsymbol{x}_t)$ and the noise response. Here $\mathcal{J}_{\mathcal{F}}$ and $\mathcal{H}_{\mathcal{F}}$ denote the Jacobian matrix and Hessian tensor, respectively. The higher-order remainder terms $\mathcal{O}(\|\boldsymbol{\epsilon}\|^3)$ cause the intermediate state $\boldsymbol{x}_t^{(n)} = \boldsymbol{x}_t + \boldsymbol{\epsilon}$ to deviate from the true underlying trajectory. Consequently, diffusion trajectories in the raw space may exhibit severe deviations from the underlying dynamical structure.

To resolve this, we map the generative process to the patch-level Koopman subspace. Let $\boldsymbol{z}^{pred}_m \in \mathbb{R}^d$ denote the corresponding patch-level state from the Dynamical Prior sequence $\boldsymbol{Z}_{pred}$. For a clean future state $\boldsymbol{z}_m \in \mathcal{M}_K$, injecting the scheduled noise conditioned on the prior yields:
\begin{equation}
\boldsymbol{z}_m^{(n)} = \sqrt{\bar{\alpha}_n} \boldsymbol{z}_m + (1 - \sqrt{\bar{\alpha}_n})\boldsymbol{z}^{pred}_m + \sqrt{1 - \bar{\alpha}_n} \boldsymbol{\epsilon}
\end{equation}

Applying the transition operator $\boldsymbol{K}$ to the perturbed state yields:
\begin{equation}
\begin{aligned}
\boldsymbol{K}\boldsymbol{z}_m^{(n)} &= \boldsymbol{K}\big(\sqrt{\bar{\alpha}_n} \boldsymbol{z}_m + (1 - \sqrt{\bar{\alpha}_n})\boldsymbol{z}^{pred}_m + \sqrt{1 - \bar{\alpha}_n} \boldsymbol{\epsilon}\big) \\
&= \sqrt{\bar{\alpha}_n} (\boldsymbol{K}\boldsymbol{z}_m) + (1 - \sqrt{\bar{\alpha}_n}) (\boldsymbol{K}\boldsymbol{z}^{pred}_m) + \sqrt{1 - \bar{\alpha}_n} (\boldsymbol{K}\boldsymbol{\epsilon})
\end{aligned}
\end{equation}

The critical distinction from the nonlinear case lies in the absence of higher-order terms. For the linear operator $\boldsymbol{K}$, which is a constant matrix independent of $\boldsymbol{z}$, all second-order partial derivatives vanish identically:
\begin{equation}
\frac{\partial^2 (\boldsymbol{K}\boldsymbol{z})_i}{\partial z_j \partial z_k} = 0, \quad \forall i,j,k \in \{1,\dots,d\}
\end{equation}

Therefore, unlike the Taylor expansion of $\mathcal{F}(\boldsymbol{x}_t + \boldsymbol{\epsilon})$ which contains $\mathcal{O}(\|\boldsymbol{\epsilon}\|^2)$ terms, the forward transition $\boldsymbol{K}\boldsymbol{z}_m^{(n)}$ is exact and contains no remainder. The evolution is decomposed into three additive terms: (i) the true underlying trajectory $\boldsymbol{K}\boldsymbol{z}_m$ scaled by $\sqrt{\bar{\alpha}_n}$, (ii) the propagated dynamical prior $\boldsymbol{K}\boldsymbol{z}^{pred}_m$ scaled by $(1-\sqrt{\bar{\alpha}_n})$, and (iii) the linearly transformed perturbation $\boldsymbol{K}\boldsymbol{\epsilon}$ scaled by $\sqrt{1-\bar{\alpha}_n}$. This dynamic maintenance significantly mitigates trajectory deviation during diffusion.

\textbf{Structural Alignment of Noise.} The linearly transformed noise $\tilde{\boldsymbol{\epsilon}} = \boldsymbol{K}\boldsymbol{\epsilon}$ follows a transformed Gaussian distribution. Since the injected noise $\boldsymbol{\epsilon} \sim \mathcal{N}(\boldsymbol{0}, \boldsymbol{I})$ is isotropic, we derive the distributional properties of the propagated noise through linear transformation. For any affine transformation $\boldsymbol{y} = \boldsymbol{A}\boldsymbol{x} + \boldsymbol{b}$ where $\boldsymbol{x} \sim \mathcal{N}(\boldsymbol{\mu}, \boldsymbol{\Sigma})$, the output follows $\boldsymbol{y} \sim \mathcal{N}(\boldsymbol{A}\boldsymbol{\mu} + \boldsymbol{b}, \boldsymbol{A}\boldsymbol{\Sigma}\boldsymbol{A}^\top)$. Setting $\boldsymbol{A} = \boldsymbol{K}$ and $\boldsymbol{b} = \boldsymbol{0}$, the expectation and covariance of the transformed noise $\tilde{\boldsymbol{\epsilon}}$ are $\mathbb{E}[\tilde{\boldsymbol{\epsilon}}] = \boldsymbol{0}$ and $\text{Cov}(\tilde{\boldsymbol{\epsilon}}) = \boldsymbol{K}\boldsymbol{I}\boldsymbol{K}^\top = \boldsymbol{K}\boldsymbol{K}^\top$.

Thus $\tilde{\boldsymbol{\epsilon}} \sim \mathcal{N}(\boldsymbol{0}, \boldsymbol{K}\boldsymbol{K}^\top)$. Let the singular value decomposition of the operator be $\boldsymbol{K} = \boldsymbol{U} \boldsymbol{\Sigma} \boldsymbol{V}^\top$, where $\boldsymbol{U}, \boldsymbol{V} \in \mathbb{R}^{d \times d}$ are orthogonal matrices and $\boldsymbol{\Sigma} = \text{diag}(\sigma_1, \dots, \sigma_d)$ contains the singular values. The covariance matrix becomes:
\begin{equation}
\boldsymbol{K}\boldsymbol{K}^\top = (\boldsymbol{U}\boldsymbol{\Sigma}\boldsymbol{V}^\top)(\boldsymbol{V}\boldsymbol{\Sigma}\boldsymbol{U}^\top) = \boldsymbol{U}\boldsymbol{\Sigma}^2\boldsymbol{U}^\top = \sum_{i=1}^{d} \sigma_i^2 \boldsymbol{u}_i \boldsymbol{u}_i^\top
\end{equation}
where $\boldsymbol{u}_i$ denotes the $i$-th column of $\boldsymbol{U}$. This derivation reveals that the propagated noise covariance is governed by the structural properties of $\boldsymbol{K}$. Geometrically, the probability density of $\tilde{\boldsymbol{\epsilon}}$ is an ellipsoid stretched strictly along the singular vectors $\{\boldsymbol{u}_i\}_{i=1}^d$, with axis lengths proportional to $\{\sigma_i\}_{i=1}^d$. Unlike isotropic noise which perturbs all directions uniformly, the Koopman-guided noise inherently aligns with the dominant transition directions of the underlying linear dynamics. Thus, perturbations are constrained within the system's intrinsic structural patterns rather than introducing spurious directions, effectively maintaining alignment with the evolutionary rules induced by the Koopman operator.

\textbf{Dynamically Consistent Decoding.} Let $\hat{\boldsymbol{Z}}_0$ denote the estimated clean subspace state obtained upon the convergence of the reverse diffusion process. The final predictions are obtained via a learned decoder $\hat{\boldsymbol{Y}}_0 = \mathcal{D}_\phi(\hat{\boldsymbol{Z}}_0)$. Supervised by DSA reconstruction objectives, this data-driven projection operates strictly after the diffusion converges. Consequently, it maps states back to the observation space without disrupting the continuous dynamics established in $\mathcal{M}_K$. Although finite-dimensional Koopman approximations introduce residuals, restricting nonlinear decoding to the final stage prevents sequential error accumulation and preserves dynamic continuity.

\subsection{Training Phase}
The training phase optimizes the denoising network $\boldsymbol{\epsilon}_\psi$ end-to-end to match the true posterior distribution. To protect the integrity of evolution-aligned representations, the Koopman encoder $\mathcal{E}_\theta$ and the analytical operator $\boldsymbol{K}$ are frozen. After sampling a uniform step $n$ and standard Gaussian noise $\boldsymbol{\epsilon}$, we compute the perturbed subspace state $\boldsymbol{Z}_n$ using the conditioned forward transition defined in Eq.~\eqref{eq:forward_marginal}. The conditional denoiser $\boldsymbol{\epsilon}_\psi(\boldsymbol{Z}_n, \boldsymbol{Z}_{pred}, n)$ is then trained to predict this injected noise, as summarized in Algorithm~\ref{alg:training}.
\begin{algorithm}[t]
\caption{Training process of KoopDiff.}
\label{alg:training}
\KwIn{Historical time series $\boldsymbol{X}_0$, ground-truth future $\tilde{\boldsymbol{Y}}_0$, pre-trained Koopman encoder $\mathcal{E}_\theta$ and operator $\boldsymbol{K}$, total diffusion steps $N$.}
\KwOut{The optimized denoising network $\boldsymbol{\epsilon}_\psi$.}
\Repeat{convergence}{
    obtain the historical representation $\boldsymbol{Z}_{hist}$ and analytical Dynamical Prior $\boldsymbol{Z}_{pred}$ using the frozen $\mathcal{E}_\theta$ and $\boldsymbol{K}$\;
    encode the ground-truth future to obtain the clean target state $\boldsymbol{Z}_0 = \mathcal{E}_\theta(\tilde{\boldsymbol{Y}}_0)$\;
    sample time step $n \sim \text{Uniform}(1, \dots, N)$ and noise $\boldsymbol{\epsilon} \sim \mathcal{N}(\boldsymbol{0}, \boldsymbol{I})$\;
    obtain the forward noised state $\boldsymbol{Z}_n$ by interpolating $\boldsymbol{Z}_0$ and $\boldsymbol{Z}_{pred}$ using \eqref{eq:reparameterization}\;
    compute the estimated noise $\hat{\boldsymbol{\epsilon}} = \boldsymbol{\epsilon}_\psi(\boldsymbol{Z}_n, \boldsymbol{Z}_{pred}, n)$ through the denoising network\;
    calculate the noise-matching loss $\mathcal{L}_{diff}$ using \eqref{eq:loss_func}\;
    take numerical optimization step on $\nabla_\psi \mathcal{L}_{diff}$\;
}
\end{algorithm}

\subsection{Inference Phase}
During inference (Algorithm~\ref{alg:inference}), we recursively sample from the reverse distribution $p_\psi(\boldsymbol{Z}_{n-1} \mid \boldsymbol{Z}_n, \boldsymbol{Z}_{pred})$. Unlike standard diffusion models, we initialize $\boldsymbol{Z}_N \sim \mathcal{N}(\boldsymbol{Z}_{pred}, \boldsymbol{I})$ to intrinsically embed the inherent temporal dynamics. At each denoising step $n$, we approximate the clean target state $\hat{\boldsymbol{Z}}_0$ using the algebraic relationship between $\boldsymbol{Z}_n$, $\boldsymbol{Z}_{pred}$, and the predicted noise $\hat{\boldsymbol{\epsilon}}$. This estimation computes the posterior mean $\boldsymbol{\mu}_n$ according to  Eq.~\eqref{eq:posterior_mean}, guiding the trajectory back to the evolution-aligned subspace. After $N$ iterations, the pre-trained decoder $\mathcal{D}_\phi$ projects the recovered state $\hat{\boldsymbol{Z}}_0$ back into the observation space, yielding the final multivariate predictions $\hat{\boldsymbol{Y}}_0$ after inverse normalization.
\begin{algorithm}[t]
\caption{Inference process of KoopDiff.}
\label{alg:inference}
\KwIn{Historical time series $\boldsymbol{X}_0$, pre-trained models $\mathcal{E}_\theta$, $\mathcal{D}_\phi$, and $\boldsymbol{K}$, total steps $N$, optimized denoiser $\boldsymbol{\epsilon}_\psi$.}
\KwOut{The probabilistic predicted future trajectory $\hat{\boldsymbol{Y}}_0$.}
obtain the historical representation $\boldsymbol{Z}_{hist}$ and analytical Dynamical Prior $\boldsymbol{Z}_{pred}$ using $\mathcal{E}_\theta$ and $\boldsymbol{K}$\;
initialize the endpoint of the reverse process $\boldsymbol{Z}_N \sim \mathcal{N}(\boldsymbol{Z}_{pred}, \boldsymbol{I})$\;
\For{$n = N$ \KwTo $1$}{
    sample $\boldsymbol{\omega} \sim \mathcal{N}(\boldsymbol{0}, \boldsymbol{I})$ if $n > 1$, else $\boldsymbol{\omega} = \boldsymbol{0}$\;
    compute the estimated noise $\hat{\boldsymbol{\epsilon}} = \boldsymbol{\epsilon}_\psi(\boldsymbol{Z}_n, \boldsymbol{Z}_{pred}, n)$\;
    approximate the clean target state $\hat{\boldsymbol{Z}}_0$ based on the forward process relationship in \eqref{eq:reparameterization}\;
    compute the posterior mean $\boldsymbol{\mu}_n$ by aggregating $\hat{\boldsymbol{Z}}_0$, $\boldsymbol{Z}_n$, and $\boldsymbol{Z}_{pred}$ using \eqref{eq:posterior_mean}\;
    obtain the denoised state $\boldsymbol{Z}_{n-1} = \boldsymbol{\mu}_n + \sqrt{\tilde{\beta}_n} \boldsymbol{\omega}$ using the posterior variance defined in \eqref{eq:posterior_dist}\;
}
decode the final estimated state $\hat{\boldsymbol{Z}}_0$ back to the observation space: $\hat{\boldsymbol{Y}}_0 = \mathcal{D}_\phi(\hat{\boldsymbol{Z}}_0)$\;
\Return $\hat{\boldsymbol{Y}}_0$\;
\end{algorithm}

\section{Experiments}
\label{sec:experiments}
\textbf{Datasets.} To evaluate our method, we select eight real-world multivariate time series datasets \cite{qiu2024tfb} from various domains. Datasets include Electricity, Exchange, Solar, Weather, ETTh1, ETTh2, ETTm1, and ETTm2. They cover a diverse range of domains including energy, economics, and climatology, presenting varying degrees of non-stationarity and challenging temporal dependencies. Following previous works \cite{wu2021autoformer, zhou2021informer}, the ETT datasets are divided into 12, 4, and 4 months for train/val/test, while the others follow a 7:1:2 split. Table~\ref{tab:dataset_stats} summarizes their basic statistical information.

\begin{table}[t]
\centering
\caption{Statistics of datasets.}
\label{tab:dataset_stats}
\resizebox{\columnwidth}{!}{
\begin{tabular}{lcccc}
\toprule
\textbf{Dataset} & \textbf{Dimension} & \textbf{Freq.} & \textbf{Time steps} & \textbf{Pred. steps} \\
\midrule
ETTh1/ETTh2    & 7   & 1 Hour & 17,420 & 192 \\
ETTm1/ETTm2    & 7   & 15 Min & 69,680 & 192 \\
Exchange    & 8   & 1 Day  & 7,588  & 192 \\
Solar     & 137 & 10 Min & 52,560 & 192 \\
Electricity & 321 & 1 Hour & 26,304 & 192 \\
Weather     & 21  & 10 Min & 52,696 & 192 \\
\bottomrule
\end{tabular}
}
\end{table}

\textbf{Baselines.} We select seven state-of-the-art probabilistic forecasting models as our baselines, including TimeGrad \cite{rasul2021autoregressive}, CSDI \cite{tashiro2021csdi}, TimeDiff \cite{shen2023non}, DiffusionTS \cite{yuan2024diffusionts}, TMDM \cite{li2024transformer}, NsDiff \cite{ye2025nonstationary}, and CW-NsDiff, a conditionally whitened variant under the CW-Gen framework \cite{yang2026conditionally}.

\begin{table*}[t]
\centering
\renewcommand{\arraystretch}{1.2}
\caption{Probabilistic results on eight datasets (best in bold). '$-$' denotes numerical overflow error.}
\label{tab:prob_results}
\resizebox{\textwidth}{!}{
\begin{tabular}{c cccccccccccccccc}
\toprule
\multirow{2}{*}{\textbf{Method}} & \multicolumn{2}{c}{\textbf{ETTh1}} & \multicolumn{2}{c}{\textbf{ETTh2}} & \multicolumn{2}{c}{\textbf{ETTm1}} & \multicolumn{2}{c}{\textbf{ETTm2}} & \multicolumn{2}{c}{\textbf{Solar}} & \multicolumn{2}{c}{\textbf{Weather}} & \multicolumn{2}{c}{\textbf{Electricity}} & \multicolumn{2}{c}{\textbf{Exchange}} \\
\cmidrule(lr){2-3} \cmidrule(lr){4-5} \cmidrule(lr){6-7} \cmidrule(lr){8-9} \cmidrule(lr){10-11} \cmidrule(lr){12-13} \cmidrule(lr){14-15} \cmidrule(lr){16-17}
& CRPS & QICE & CRPS & QICE & CRPS & QICE & CRPS & QICE & CRPS & QICE & CRPS & QICE & CRPS & QICE & CRPS & QICE \\
\midrule
TimeGrad (2021) & 0.589 & 5.281 & 1.001 & 6.894 & 0.658 & 6.315 & 0.876 & 6.571 & 0.399 & 8.688 & 0.418 & 6.533 & 0.326 & 7.238 & 0.804 & 8.427 \\
CSDI (2021)     & 0.483 & 3.753 & 0.618 & 3.545 & 0.497 & 3.213 & 0.663 & 7.844 & 0.504 & 11.649 & 0.419 & 6.049 & 0.558 & 7.480 & 0.647 & 5.557 \\
TimeDiff (2023) & 0.466 & 14.192 & 0.478 & 14.843 & 0.467 & 14.781 & 0.316 & 13.628 & 0.685 & 15.033 & 0.299 & 13.241 & 0.754 & 15.466 & 0.430 & 14.649 \\
DiffusionTS (2024)   & 0.594 & 5.561 & 1.104 & 9.355 & 0.541 & 5.315 & 0.947 & 9.193 & 0.466 & \underline{5.223} & 0.333 & \underline{3.507} & 0.633 & 8.205 & 1.251 & 10.411 \\
TMDM (2024)     & 0.408 & 2.640 & 0.394 & 3.140 & 0.376 & 3.059 & 0.275 & \underline{1.872} & 0.352 & 9.403 & \underline{0.233} & \textbf{3.013} & 0.438 & 9.981 & 0.371 & 5.905 \\
NsDiff (2025)   & 0.411 & 1.858 & 0.355 & 2.684 & 0.367 & 1.970 & 0.268 & 3.095 & \underline{0.250} & 5.891 & 0.244 & 4.325 & \underline{0.290} & \underline{7.007} & 0.356 & 6.374 \\
CW-NsDiff (2026)& \underline{0.364} & \underline{1.616} & \underline{0.309} & \underline{1.694} & \underline{0.361} & \underline{1.826} & \underline{0.243} & 2.669 & 0.359 & 7.071 & 0.260 & 4.504 & -- & -- & \underline{0.323} & \underline{5.549} \\
KoopDiff (Ours) & \textbf{0.349} & \textbf{1.374} & \textbf{0.306} & \textbf{1.640} & \textbf{0.302} & \textbf{1.815} & \textbf{0.235} & \textbf{1.246} & \textbf{0.248} & \textbf{4.427} & \textbf{0.232} & 5.458 & \textbf{0.249} & \textbf{6.212} & \textbf{0.247} & \textbf{5.471} \\
\bottomrule
\end{tabular}
}
\end{table*}

\begin{table*}[t]
\centering
\renewcommand{\arraystretch}{1.2}
\caption{Deterministic results on eight datasets (best in bold). '$-$' denotes numerical overflow error.}
\label{tab:det_results}
\resizebox{\textwidth}{!}{
\begin{tabular}{c cccccccccccccccc}
\toprule
\multirow{2}{*}{\textbf{Method}} & \multicolumn{2}{c}{\textbf{ETTh1}} & \multicolumn{2}{c}{\textbf{ETTh2}} & \multicolumn{2}{c}{\textbf{ETTm1}} & \multicolumn{2}{c}{\textbf{ETTm2}} & \multicolumn{2}{c}{\textbf{Solar}} & \multicolumn{2}{c}{\textbf{Weather}} & \multicolumn{2}{c}{\textbf{Electricity}} & \multicolumn{2}{c}{\textbf{Exchange}} \\
\cmidrule(lr){2-3} \cmidrule(lr){4-5} \cmidrule(lr){6-7} \cmidrule(lr){8-9} \cmidrule(lr){10-11} \cmidrule(lr){12-13} \cmidrule(lr){14-15} \cmidrule(lr){16-17}
& MSE & MAE & MSE & MAE & MSE & MAE & MSE & MAE & MSE & MAE & MSE & MAE & MSE & MAE & MSE & MAE \\
\midrule
TimeGrad (2021) & 0.884 & 0.724 & 1.263 & 1.046 & 0.959 & 0.705 & 0.857 & 0.699 & 0.733 & 0.704 & 0.402 & 0.412 & 0.382 & 0.420 & 1.280 & 0.937 \\
CSDI (2021)     & 0.836 & 0.627 & 1.386 & 0.958 & 0.829 & 0.662 & 1.490 & 0.835 & 0.767 & 0.740 & 0.516 & 0.494 & 0.940 & 0.786 & 1.078 & 0.867 \\
TimeDiff (2023) & 0.519 & \underline{0.480} & 0.417 & 0.454 & 0.537 & 0.478 & 0.264 & \underline{0.333} & 0.793 & 0.699 & 0.257 & 0.321 & 0.864 & 0.763 & 0.385 & 0.438 \\
DiffusionTS (2024)   & 1.075 & 0.772 & 2.976 & 1.343 & 0.954 & 0.720 & 1.892 & 1.144 & 0.758 & 0.709 & 0.399 & 0.428 & 1.029 & 0.824 & 3.009 & 1.421 \\
TMDM (2024)     & 0.592 & 0.544 & 0.544 & 0.514 & 0.451 & \underline{0.437} & 0.283 & 0.376 & \underline{0.246} & 0.306 & 0.267 & 0.315 & 0.248 & 0.346 & 0.411 & 0.478 \\
NsDiff (2025)   & 0.604 & 0.543 & 0.471 & 0.459 & \underline{0.440} & 0.438 & 0.272 & 0.343 & 0.261 & \underline{0.303} & 0.250 & \underline{0.300} & \underline{0.216} & \underline{0.311} & \underline{0.258} & \underline{0.375} \\
CW-NsDiff (2026)  & \underline{0.506} & 0.481 & \underline{0.396} & \underline{0.421} & 0.506 & 0.476 & \underline{0.254} & 0.370 & 0.368 & 0.387 & \underline{0.236} & 0.327 & -- & -- & 0.455 & 0.394 \\
KoopDiff (Ours) & \textbf{0.481} & \textbf{0.455} & \textbf{0.360} & \textbf{0.385} & \textbf{0.393} & \textbf{0.405} & \textbf{0.252} & \textbf{0.311} & \textbf{0.221} & \textbf{0.292} & \textbf{0.215} & \textbf{0.258} & \textbf{0.180} & \textbf{0.281} & \textbf{0.238} & \textbf{0.316} \\
\bottomrule
\end{tabular}
}
\end{table*}

\textbf{Metrics.} We assess probabilistic forecasting performance using two widely acknowledged metrics: Continuous Ranked Probability Score (CRPS) \cite{matheson1976scoring} and Quantile Interval Coverage Error (QICE) \cite{han2022card}. Additionally, point forecasting is evaluated using Mean Squared Error (MSE) and Mean Absolute Error (MAE). 

The CRPS measures the discrepancy between the predicted cumulative distribution function (CDF) $F$ and the ground-truth observation $x$:
\begin{equation}
\text{CRPS}(F, x) = \int_{\mathbb{R}} (F(z) - \mathbb{I}\{x \leq z\})^2 dz
\end{equation}
where $\mathbb{I}\{\cdot\}$ is the indicator function. We approximate the intractable $F$ using the empirical CDF constructed from $100$ generated samples.

The QICE evaluates the calibration quality of the estimated uncertainty. By dividing the predicted distribution into $M$ equiprobable intervals, QICE computes the mean absolute error between the empirical coverage proportion $r_m$ and the ideal proportion $1/M$:
\begin{equation}
\text{QICE} = \frac{1}{M} \sum_{m=1}^M \left| r_m - \frac{1}{M} \right|
\end{equation}

Following previous works \cite{ye2025nonstationary}, we set $M=10$. Note that all reported QICE values are scaled by a factor of 100 for clarity of presentation. A lower QICE indicates accurate variance estimation without over/under-confidence.

\textbf{Implementation Details.} All experiments are run on a 24GB NVIDIA RTX 4090 GPU. Following standard long-term forecasting settings, we set the historical look-back window to $T=168$ and the prediction horizon to $H=192$. The Koopman subspace and diffusion models are sequentially trained using the Adam \cite{kingma2014adam} optimizer (batch size 32) equipped with an early stopping mechanism. For the subspace encoder, we utilize a patch length of $P=24$, a hidden dimension of $d=128$, and set $\lambda_{dmd}=10^{-2}$. For generation, the diffusion process uses $N=20$ timesteps and a cosine beta schedule to smoothly retain structural information. During inference, we sample $S=100$ independent trajectories per input to construct the target distribution. To ensure fairness, all baselines are strictly evaluated under their officially recommended optimal configurations. All reported results are averaged over five independent runs.

\subsection{Main Results}
\label{sec:main_results}
As shown in Tables~\ref{tab:prob_results} and \ref{tab:det_results}, KoopDiff achieves the best overall performance in both probabilistic and deterministic forecasting. Compared to the previous state-of-the-art model CW-NsDiff, our framework demonstrates significant improvements in probabilistic forecasting metrics. For instance, the QICE metric on the ETTm2 dataset decreases by 53.3\%, indicating significantly better-calibrated confidence intervals. Similarly, the CRPS on the financial Exchange dataset drops by 23.5\%, reflecting a highly accurate distribution fit. Furthermore, ETTh1's QICE reduces by 15.0\% and ETTm1's CRPS drops by 16.3\%, demonstrating that our method maintains stable predictive superiority regardless of the sampling frequency or specific temporal characteristics.

We note that KoopDiff's QICE on the Weather dataset is slightly behind TMDM. While the Koopman operator excellently captures overall trends (yielding the best CRPS and MSE), its linear nature tends to smooth out rapid local noise, slightly affecting the precision of its uncertainty intervals.

\begin{figure*}[t]
    \centering
    \includegraphics[width=\linewidth]{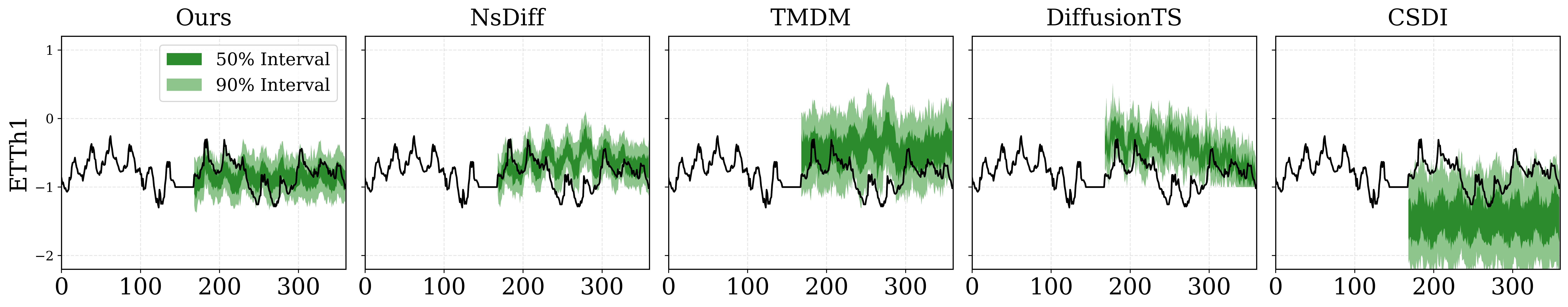}
    \caption{Prediction intervals on ETTh1 (median, 50\%/90\% intervals, and test set ground-truth in black).}
    \label{fig:main}
\end{figure*}

Overall, whether generating trajectories directly or refining priors, previous methods inject noise within the nonlinear observation space, which tends to disrupt dynamic continuity. By restricting the diffusion process strictly within the linear Koopman subspace, KoopDiff aligns intermediate generative states with the underlying dynamics, providing tight uncertainty intervals that more closely follow the true system evolution. Figure~\ref{fig:main} visualizes example prediction results on the ETTh1 dataset. As illustrated, KoopDiff tracks the ground-truth trajectory more accurately than other competitive models, capturing overall trends with tighter and better-calibrated uncertainty intervals.

\subsection{Ablation Study}
\label{sec:ablation}
We evaluate four variants of KoopDiff on ETTh1, Exchange, and Solar to validate its core components. (1) \textbf{w/o Koopman Space}: replaces the linear Koopman subspace with a standard nonlinear representation space, where a neural network predicts the future representation as the prior mean for diffusion. (2) \textbf{w/o Dynamical Prior}: removes dynamic guidance and uses a standard normal distribution $\mathcal{N}(\boldsymbol{0}, \boldsymbol{I})$ as the diffusion terminal prior. To ablate the Dynamical Subspace Alignment (DSA) mechanism, (3) \textbf{w/o Subspace Alignment}: removes the direct structural alignment constraint and retains only end-to-end forecasting and reconstruction errors, while (4) \textbf{w/o Stop-Gradient}: retains the DSA objective but removes the stop-gradient operator.

As shown in Table \ref{tab:ablation_study}, KoopDiff achieves the best deterministic and probabilistic performance. Replacing the Koopman subspace with a standard nonlinear space (w/o Koopman Space) results in marked performance degradation, suggesting that a nonlinear representation alone is insufficient to address the core challenge. Without the linear Koopman structure, diffusion lacks an explicit anchor to the underlying evolution and is less able to maintain temporal consistency. Removing dynamic guidance (w/o Dynamical Prior) similarly forces the model to reconstruct complex transitions from scratch, thereby enlarging the generative search space and increasing optimization difficulty. Performance also declines without subspace alignment (w/o Subspace Alignment), which we attribute to structural drift between representation learning and linear evolution and the consequent instability of the dynamical prior. Finally, removing stop-gradient (w/o Stop-Gradient) remains suboptimal, likely due to early interference between representation encoding and operator fitting during joint optimization. Collectively, these results demonstrate the importance of performing diffusion within an evolution-aligned linear subspace.
\begin{table}[t]
    \centering
    \renewcommand{\arraystretch}{1.2}
    \caption{Ablation study of KoopDiff variants across three datasets.}
    \label{tab:ablation_study}
    \resizebox{\columnwidth}{!}{
        \begin{tabular}{c cc cc cc}
            \toprule
            \multirow{2}{*}{\textbf{Variant}} & \multicolumn{2}{c}{\textbf{ETTh1}} & \multicolumn{2}{c}{\textbf{Exchange}} & \multicolumn{2}{c}{\textbf{Solar}} \\
            \cmidrule(lr){2-3} \cmidrule(lr){4-5} \cmidrule(lr){6-7}
            & CRPS & MSE & CRPS & MSE & CRPS & MSE \\
            \midrule
            w/o Koopman Space & 0.427 & 0.737 & 0.337 & 0.331 & 0.446 & 0.405 \\
            w/o Dynamical Prior & 0.419 & 0.726 & 0.314 & 0.310 & 0.386 & 0.353 \\
            w/o Subspace Alignment & 0.367 & 0.506 & 0.320 & 0.326 & 0.381 & 0.334 \\
            w/o Stop-Gradient & 0.351 & 0.485 & 0.275 & 0.263 & 0.296 & 0.227 \\
            KoopDiff & \textbf{0.349} & \textbf{0.481} & \textbf{0.247} & \textbf{0.238} & \textbf{0.248} & \textbf{0.221} \\
            \bottomrule
        \end{tabular}
    }
\end{table}

\subsection{Model Analysis}
\label{sec:model_analysis}
\textbf{Inference Efficiency.}
We evaluate KoopDiff's inference efficiency against baselines on ETTh1. Under identical settings, inference time is measured as the average time to generate the full target distribution ($S=100$ trajectories) per input sequence. For baselines with a pre-training phase, the total parameter count includes all parameters of both pre-trained condition models and main diffusion networks. As shown in Table \ref{tab:efficiency}, KoopDiff achieves the lowest inference time across all horizons with only 1.51M trainable parameters, demonstrating superior computational scalability.

The inference efficiency of KoopDiff over existing diffusion models stems from our decoupled design:
(i) Instead of parameter-heavy networks, KoopDiff analytically computes the Dynamical Prior via the linear Koopman operator. Inferring future states merely requires lightweight matrix multiplications. This parameter-free evolution relieves the denoiser, narrows the search space, and reduces parameter count.
(ii) By fundamentally shrinking the generative search space, the Dynamical Prior allows KoopDiff to achieve stable convergence in merely 20 denoising steps, whereas traditional baselines typically require 50 to 100 steps. This inherent step reduction translates directly to a substantial acceleration in inference.
(iii) It generates future trajectories non-autoregressively, which avoids the cumulative computational overhead of autoregressive decoding in each time step as seen in TimeGrad.
\begin{table}[t]
	\centering
	\caption{Comparison of trainable parameters and single-sequence inference time (ms) across varying prediction horizons on ETTh1.}
	\label{tab:efficiency}
	\resizebox{\linewidth}{!}{
		\begin{tabular}{cccccc}
			\toprule
			\multirow{2}{*}{\textbf{Method}} & \multirow{2}{*}{\textbf{\# of Trainable Params}} & \multicolumn{4}{c}{\textbf{Inference Time (ms / sequence)}} \\
			\cmidrule(lr){3-6}
			& & \textbf{$H = 96$} & \textbf{$H = 192$} & \textbf{$H = 336$} & \textbf{$H = 720$} \\
			\midrule
			KoopDiff & 1.51M & \textbf{11.0} & \textbf{12.6} & \textbf{44.4} & \textbf{62.6} \\
			\midrule
			TMDM & 9.07M & \underline{56.8} & \underline{63.5} & \underline{68.5} & \underline{77.0} \\
			CW-NsDiff & 16.63M & 99.7 & 131.2 & 140.7 & 203.0 \\
			NsDiff & 9.47M & 181.3 & 220.5 & 230.3 & 256.5 \\
			TimeDiff & 3.09M & 533.0 & 550.1 & 614.6 & 684.5 \\
			CSDI & 7.90M & 3236.3 & 3359.2 & 3542.9 & 4939.6 \\
            DiffusionTS & 1.57M & 5407.2 & 5446.5 & 5639.8 & 5978.3 \\
			TimeGrad & 2.13M & 4259.2 & 6132.4 & 11122.7 & 23704.4 \\
			\bottomrule
		\end{tabular}
	}
\end{table}

\begin{figure}[t]
    \centering
    \includegraphics[width=0.48\columnwidth]{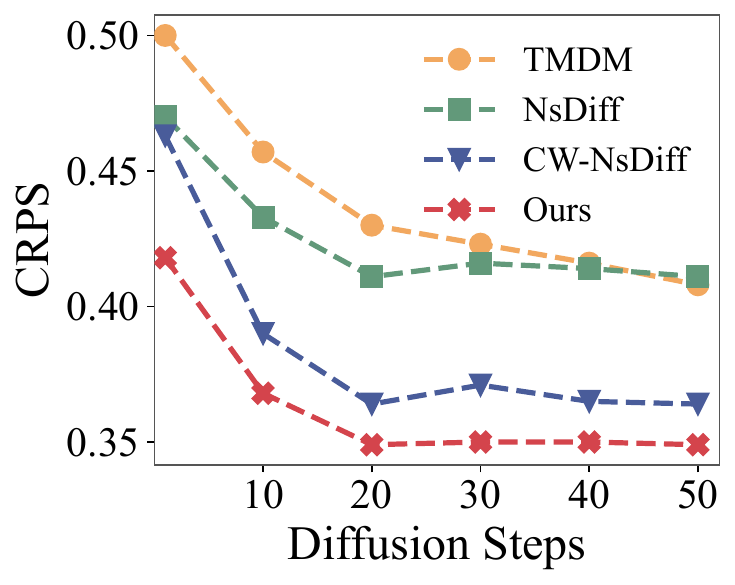}
    \hfill
    \includegraphics[width=0.48\columnwidth]{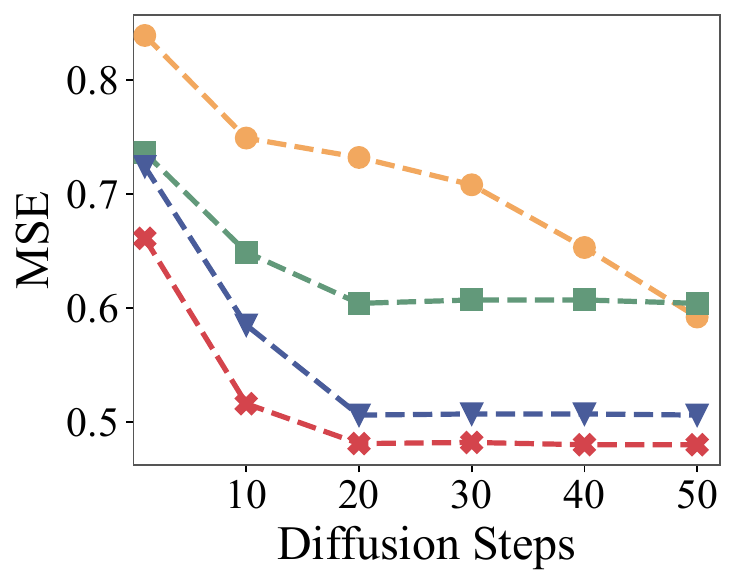}
    
    \caption{Sampling stability across varying diffusion steps on ETTh1.}
    \label{fig:timesteps_stability}
\end{figure}

\textbf{Sampling Stability.}
As shown in Figure~\ref{fig:timesteps_stability}, to investigate robustness and convergence efficiency, we evaluate KoopDiff against baselines across varying diffusion timesteps. Traditional diffusion models are sensitive to sampling steps, relying on lengthy iterative denoising to optimize performance. In contrast, KoopDiff demonstrates strong stability and rapid convergence. Guided by the underlying Dynamical Prior, our model stabilizes at a low error level within 20 steps. By directly anchoring the diffusion endpoint to the analytical linear evolution, KoopDiff imposes a strict evolution-aligned bound on the generative search space. The model focuses entirely on capturing the residual uncertainty around this underlying trajectory, facilitating highly efficient and stable denoising trajectories. Notably, KoopDiff provides reliable predictions even with very few steps, while models without dynamical priors fail to maintain accuracy in such cases.

\textbf{Horizon Scalability.}
Table \ref{tab:long_term_stability} illustrates the forecasting robustness of KoopDiff against baselines across varying prediction horizons. Naturally, forecasting errors increase for all models as the horizon extends, due to growing uncertainty. However, KoopDiff consistently achieves the lowest CRPS and MSE across all lengths. In standard long-term generation, maintaining strict temporal coherence across extended horizons becomes increasingly difficult, often leading to structural degradation. By contrast, KoopDiff relies on the global linear evolution $\boldsymbol{z}_{t+m} = \boldsymbol{K}^m \boldsymbol{z}_t$. This strict linear transition inherently maintains high temporal coherence. By explicitly modeling the global temporal dynamics through the Koopman operator, our framework provides the diffusion process with an accurate evolution-aligned constraint, effectively mitigating the performance degradation common in standard long-term generation.
\begin{table}[t]
    \centering
    \renewcommand{\arraystretch}{1.2}
    \caption{Horizon scalability across varying prediction lengths on ETTh1.}
    \label{tab:long_term_stability}
    \resizebox{\columnwidth}{!}{
        \begin{tabular}{c cc cc cc cc}
            \toprule
            \multirow{2}{*}{\textbf{Method}} & \multicolumn{2}{c}{\textbf{$H=96$}} & \multicolumn{2}{c}{\textbf{$H=192$}} & \multicolumn{2}{c}{\textbf{$H=336$}} & \multicolumn{2}{c}{\textbf{$H=720$}} \\
            \cmidrule(lr){2-3} \cmidrule(lr){4-5} \cmidrule(lr){6-7} \cmidrule(lr){8-9}
            & CRPS & MSE & CRPS & MSE & CRPS & MSE & CRPS & MSE \\
            \midrule
            TMDM & 0.393 & 0.549 & 0.408 & 0.592 & 0.493 & 0.803 & 0.560 & 0.969 \\
            NsDiff & 0.366 & 0.521 & 0.411 & 0.604 & 0.458 & 0.739 & 0.473 & 0.863 \\
            CW-NsDiff & 0.356 & 0.458 & 0.364 & 0.506 & 0.426 & 0.662 & 0.486 & 0.811 \\
            KoopDiff & \textbf{0.321} & \textbf{0.397} & \textbf{0.349} & \textbf{0.481} & \textbf{0.410} & \textbf{0.634} & \textbf{0.469} & \textbf{0.769} \\
            \bottomrule
        \end{tabular}
    }
\end{table}

\begin{figure}[t]
    \centering
    \includegraphics[width=1\linewidth]{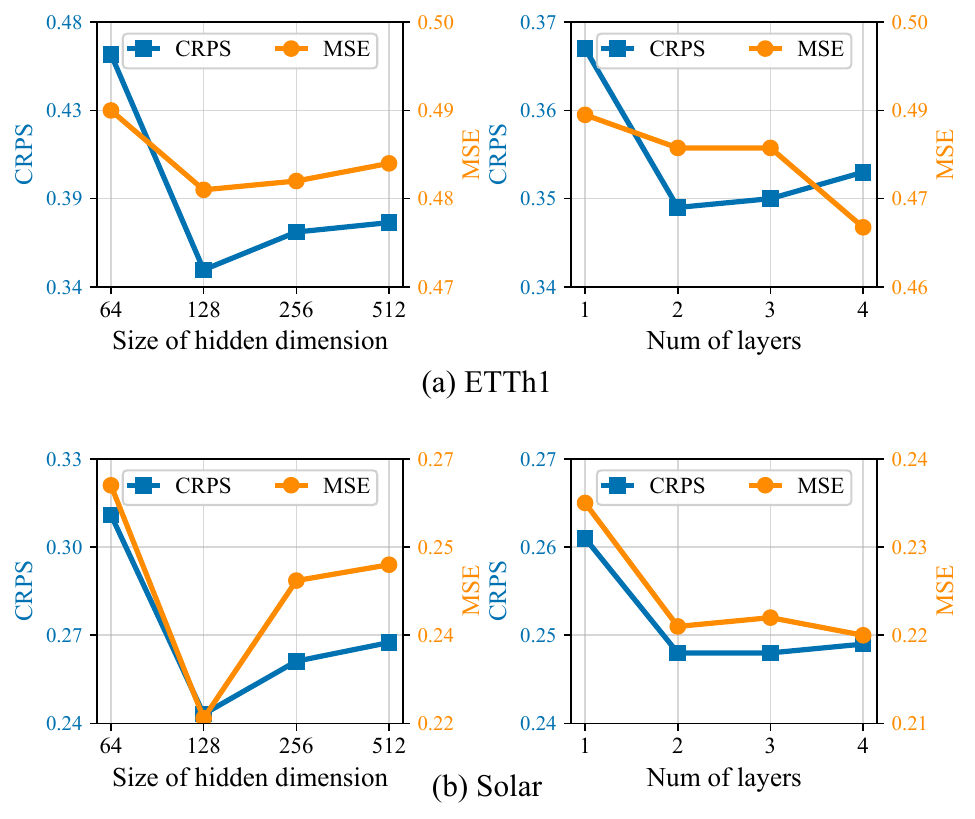}
    \caption{Hyperparameter sensitivity of the hidden dimension and encoder layers.}
    \label{fig:param_sensitivity}
\end{figure}

\textbf{Hyperparameter Sensitivity.}
We investigate the sensitivity of KoopDiff to the hidden dimension and the number of network layers on ETTh1 and Solar. As shown in Figure~\ref{fig:param_sensitivity}, moderate settings yield the best forecasting performance. In the Koopman representation, the hidden dimension determines the number of basis functions spanning the linear subspace. A small dimension provides insufficient capacity for complex temporal dynamics, whereas an excessively large dimension introduces redundancy and increases the risk of ill-conditioning during DMD-based operator estimation, potentially leading to unstable transitions. Regarding the number of network layers, increasing it beyond a moderate setting provides no further CRPS improvement. Since the Koopman operator captures global temporal evolution, more network layers offer limited benefit for local feature extraction while increasing computational overhead. Thus, moderate settings for both hyperparameters provide the best trade-off between forecasting accuracy and efficiency.

\subsection{Case Study}
\label{sec:Case Study}
\begin{figure}[t]
    \centering
    \includegraphics[width=0.9\linewidth]{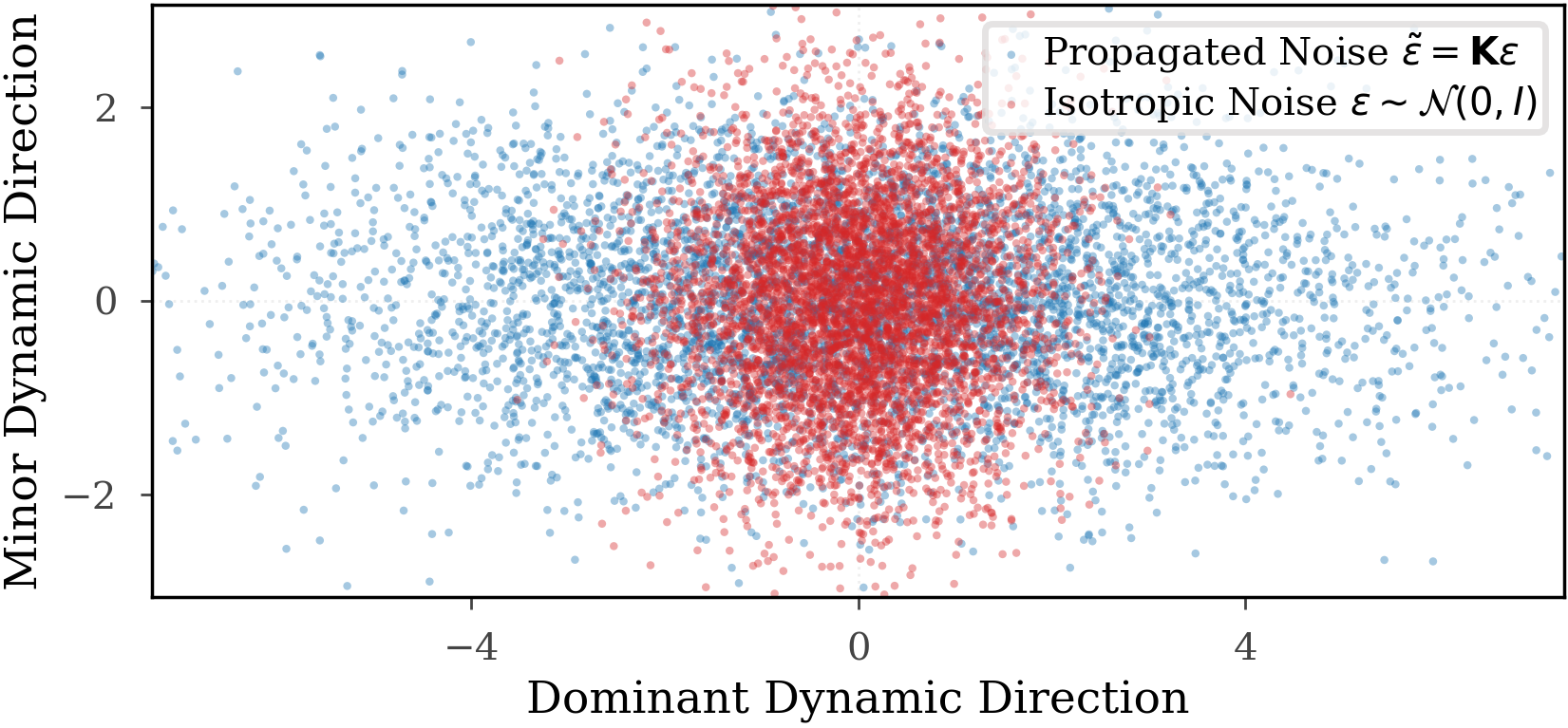}
    \caption{Geometric distribution of propagated noise. The probability density is visualized within the Koopman subspace on ETTh1.}
    \label{fig:Noise_Ellipsoid}
\end{figure}

\textbf{Empirical Validation of Noise Alignment.} 
This trajectory coherence originates from how noise is geometrically propagated. As theoretically analyzed in \S\ref{sec:proof}, explicitly transforming the noise via the Koopman operator reshapes the isotropic Gaussian distribution. We empirically verify this via PCA in Figure~\ref{fig:Noise_Ellipsoid}, projecting the noise distribution onto the system's dominant and minor transition directions. As illustrated, while the standard isotropic Gaussian noise forms a uniform circle, the Koopman-propagated noise stretches into an ellipsoid closely aligned with the dominant transition direction. This structural alignment guides generative perturbations to act sequentially along the underlying dynamics rather than randomly destroying them.

\textbf{Simplifying Denoising Optimization.} 
Maintaining dynamic continuity directly simplifies generative optimization. Grounded in Denoising Score Matching \cite{vincent2011connection, song2021scorebased}, the generative process is guided by the score function, which forms a vector field directing the reverse diffusion process. Formally, it is defined as the gradient of the log-probability density:
\begin{equation}
    \boldsymbol{s}(\boldsymbol{Z}_n, n) = \nabla_{\boldsymbol{Z}_n} \log p_n(\boldsymbol{Z}_n)
\end{equation}
where $\boldsymbol{Z}_n$ denotes the state at diffusion step $n$, and $p_n(\boldsymbol{Z}_n)$ represents its marginal probability density. Since the true marginal $p_n(\boldsymbol{Z}_n)$ is intractable, Denoising Score Matching proves that matching this true score is mathematically equivalent to matching the tractable conditional score, which ultimately corresponds to predicting the injected noise $\boldsymbol{\epsilon}$. We evaluate this score field at a 50\% noise level using two metrics: \textit{Score Coherence} (the average pairwise cosine similarity of the score vectors across samples) and \textit{Gradient Magnitude} (the average $\textit{L}2$ norm of the vectors). As shown in Table~\ref{tab:score_metrics}, because KoopDiff inherently aligns with the system's transition directions, it improves score coherence by 30.8\% and reduces gradient magnitude by 44.2\%, effectively mitigating gradient oscillation.
\begin{table}[t]
	\centering
	\caption{Comparison of the high-dimensional score field at a 50\% noise level on ETTh1.}
	\label{tab:score_metrics}
	\resizebox{\columnwidth}{!}{
		\begin{tabular}{ccc}
			\toprule
			\textbf{Method} & \textbf{Score Coherence ($\uparrow$)} & \textbf{Gradient Magnitude ($\downarrow$)} \\
			\midrule
			NsDiff & 0.078 & 2.693 \\
			KoopDiff & \textbf{0.102} & \textbf{1.504} \\
			\midrule
			\textit{Improvement} & +30.77\% & -44.15\% \\
			\bottomrule
		\end{tabular}
	}
\end{table}

\begin{figure}[t]
    \centering
    \includegraphics[width=1\linewidth]{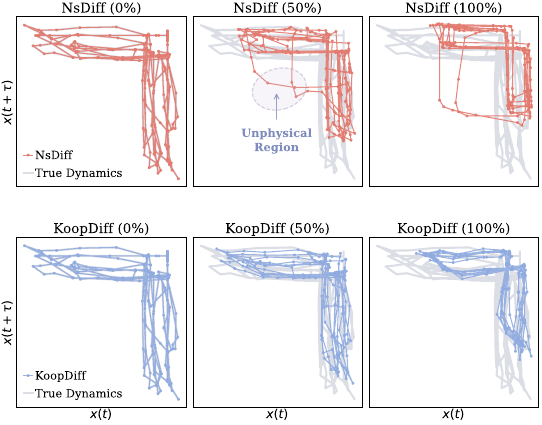}
    \caption{Intermediate phase space trajectories at varying forward noise levels on ETTh1.}
    \label{fig:CaseStudy}
\end{figure}

\textbf{Empirical Verification of Dynamic Continuity.} 
How can we reconstruct and visualize a complex system's true trajectory from a 1D observation curve? Takens' embedding theorem \cite{takens2006detecting} provides the answer: a single time series inherently encodes the system's full dynamics. By augmenting current observations with their time-delayed states (with a delay $\tau$), we reconstruct a phase space that geometrically mirrors the true underlying trajectory. As shown in Figure~\ref{fig:CaseStudy}, standard diffusion in the observation space suffers from nonlinear Taylor remainders. Unconstrained isotropic noise pushes intermediate states into unphysical regions. In contrast, KoopDiff restricts diffusion within the linear subspace, facilitating exact linear transitions without higher-order distortion. Consequently, KoopDiff effectively mitigates non-physical trajectory drift, guiding intermediate states to remain dynamically coherent. While KoopDiff may still exhibit minor trajectory drift at extreme noise levels, it consistently demonstrates superior robustness and improved dynamical fidelity compared to NsDiff. Quantitatively, this mitigation of non-physical trajectory drift directly reduces extreme prediction outliers, as reflected in our improved CRPS and QICE scores.

\section{Conclusion}
We present Koopman-Guided Diffusion (KoopDiff), a probabilistic forecasting framework that performs diffusion within a learned Koopman-aligned subspace. By integrating Dynamical Subspace Alignment (DSA) with analytical Koopman predictions as a Dynamical Prior, KoopDiff guides generative perturbations according to the learned transition structure, mitigating dynamical distortion and encouraging temporal continuity. Experiments on multiple real-world datasets show that KoopDiff achieves state-of-the-art probabilistic forecasting accuracy while substantially improving inference efficiency, demonstrating its effectiveness and computational scalability for multivariate time series analysis. Future work will extend KoopDiff to more complex scenarios, such as irregularly sampled time series.

\begin{acks}
The research was partially supported by Anhui Provincial Science and Technology Innovation Program 202523o09050015 and 202523o09050019 and the China National Natural Science Foundation with No. 92567301 and 62132018.
\end{acks}


\section*{GenAI Usage Disclosure}
In this paper, GenAI tools were utilized for language polishing and grammar refinement. All content related to model architecture, experimental design, and results analysis was authored by the team, with GenAI tools serving solely as productivity aids.

\bibliographystyle{ACM-Reference-Format}
\balance
\bibliography{sample-base}

\end{document}